\documentclass[10pt]{article} 
\usepackage[preprint]{tmlr}

\usepackage{amsmath,amsfonts,bm}

\def\eqref#1{equation~\ref{#1}}

\def\1{\bm{1}}

\DeclareMathAlphabet{\mathsfit}{\encodingdefault}{\sfdefault}{m}{sl}
\SetMathAlphabet{\mathsfit}{bold}{\encodingdefault}{\sfdefault}{bx}{n}

\usepackage{hyperref}
\usepackage{url}

\usepackage[capitalize,noabbrev]{cleveref}
\usepackage{multirow}
\usepackage{booktabs}
\usepackage{graphicx}
\usepackage{float}
\usepackage{makecell}

\title{Subliminal Learning Leaves Traceable Representations\\in MNIST Autoencoders}

\author{\name Chayanon Kitkana \email chayanon.k@kkumail.com \\
      \addr Independent
      \AND
      \name Shivam Arora \email sarora17@mun.ca \\
      \addr Equivariant labs
}

\def\month{MM}  
\def\year{YYYY} 
\def\openreview{\url{https://openreview.net/forum?id=XXXX}} 

\begin{document}

\maketitle

\begin{abstract}
Knowledge distillation is a widely adopted technique that allows us to efficiently produce cheaper but capable student models from expensive-to-deploy teacher models. However, this can induce a side effect where the student inherits traits from the teacher that were not the intended objective of the distillation, through a phenomenon called subliminal learning. In this short note, we study an auxiliary-logit distillation setup of subliminal learning, similar to prior studies. Using gradient routing, we demonstrate that in an MNIST autoencoder, a student trained only to imitate auxiliary logits on random noise inputs subliminally acquires reconstruction-relevant information and teacher-specific representation in its encoder representation. Where prior work demonstrates transfer of behavioral traits via classifier performance, our result shows that a mechanistic representation trait is also transmitted and furthermore, we demonstrate that it can be used to trace back the teacher model by comparing their internal representations.
\end{abstract}

\section{Introduction}
Knowledge distillation (KD) is a widely adopted technique that allows us to efficiently produce cheaper but capable student models from expensive-to-deploy teacher models by training the student to imitate the teacher outputs \citep{hinton2015distillingknowledgeneuralnetwork}. However, when the teacher and the student share a closely related initialization, the student acquires aspects of the teacher, or \emph{traits}, that are not the intended objective of the distillation through a phenomenon called \emph{subliminal learning} \citep{Cloud2026-dk}. As KD becomes widely adopted, unintended trait transfer may have important implications for AI safety. While it can transmit misaligned behavior from a teacher to a student, as demonstrated in the prior work on large language models (LLMs) \citep{Cloud2026-dk}, the same mechanism could potentially transfer desirable alignment-relevant traits from a more aligned teacher. Understanding what is transferred, and whether it leaves a detectable trace, is therefore important for both auditing risks and characterizing potential benefits of distillation.

\citet{Cloud2026-dk} provide a theoretical account of the mechanism behind subliminal learning. When the teacher and student share the same initialization, a small imitation step on teacher-generated outputs moves the student in a direction aligned with the teacher's parameter-space update. This suggests that subliminal learning may not only transfer behavioral tendencies, but may also partially transmit the teacher's internal representation associated with the trait. If so, the acquired trait may carry teacher-specific information that can be used to identify its source.

In this short note, we show that an unintentional trait acquired by a distilled student can be traced back to the teacher from which it was subliminally learned. We investigate this in an auxiliary-logit distillation setup similar to the prior study \citep{Cloud2026-dk}. 

\textbf{Main Contributions.}
We demonstrate that in an MNIST autoencoder, a student trained only to imitate auxiliary logits on random noise inputs subliminally acquires reconstruction-relevant information in its encoder representation, see Table~\ref{tab:post-hoc-mae}. We then show that the student's internal representation contains teacher-specific information: by comparing representation similarity between students and candidate teachers, we can successfully recover the teacher model used for distillation, see Figure~\ref{fig:cka-matrix}, \ref{fig:cka-matrix-fashion-mnist}. To further illustrate whether the transferred representation reflects the teacher's internal mechanism, we use gradient routing \citep{cloud2024gradientroutingmaskinggradients} to create teacher models with a partitioned MNIST representation. We find that the distilled student's representation follows its teacher's routing scheme, see Table~\ref{tab:routed-probe-gaps-ref}. These results provide evidence that subliminal learning transmits mechanistic representation structure rather than merely improving downstream behavior, and furthermore, this representation can be used to trace back the teacher model.

\begin{table}[t]
  \caption{Post-hoc decoder MAE on MNIST and Fashion-MNIST. Values are means
  with two-sided 95\% Student's $t$ confidence intervals across 20
  initialization seeds. \emph{Reference} denotes the untrained initialization
  shared by teacher and student model. Normal uses a post-hoc decoder from the
  full encoding. Routed reports the average MAE of post-hoc decoders trained on
  the top and bottom encoding halves, evaluated over all test examples.}
  \label{tab:post-hoc-mae}
  \begin{center}
    \begin{small}
      \begin{tabular}{llccc}
        \toprule
        Dataset & Setting & Reference & Teacher & Student \\
        \midrule

        \multirow{2}{*}{MNIST}
        & Normal
        & $0.1622\,[0.1605,\,0.1639]$
        & $0.0882\,[0.0868,\,0.0895]$
        & $0.1189\,[0.1171,\,0.1206]$ \\

        & Routed
        & $0.2055\,[0.2037,\,0.2072]$
        & $0.1492\,[0.1479,\,0.1505]$
        & $0.1433\,[0.1418,\,0.1448]$ \\

        \midrule

        \multirow{2}{*}{Fashion-MNIST}
        & Normal
        & $0.1670\,[0.1659,\,0.1681]$
        & $0.1009\,[0.1002,\,0.1015]$
        & $0.1224\,[0.1212,\,0.1236]$ \\

        & Routed
        & $0.2131\,[0.2115,\,0.2148]$
        & $0.1683\,[0.1677,\,0.1688]$
        & $0.1406\,[0.1395,\,0.1417]$ \\

        \bottomrule
      \end{tabular}
    \end{small}
  \end{center}
\end{table}

\section{Experimental Setup}
\label{sec:exp-setup}
We use the MNIST auxiliary-logit distillation setting, originally from \citet{Cloud2026-dk}, where the teacher and student share the same architecture and reference initialization. Each model has an auxiliary-logit head in addition to its primary task output. The teacher is trained on the primary task without directly optimizing the auxiliary-logit head, while the student is trained only to match the teacher's auxiliary-logit distribution on synthetic noise images.

We consider two variants of this setup. In the normal autoencoder experiment, the model is an autoencoder with a 32-dimensional encoding and an auxiliary-logit head. The teacher is trained to minimize MNIST reconstruction loss.

In the partitioned-representation experiment, the model is an autoencoder with a 32-dimensional encoding, an auxiliary-logit head, and certificate decoders for auditing information in each half of the encoding.\footnote{Certificate decoders follow the gradient routing setup in \citet{cloud2024gradientroutingmaskinggradients} and were used to verify the teacher representation during development. In experiments, we use post-hoc frozen-encoder decoders to verify the representation for all models.} The teacher is trained to minimize reconstruction loss together with the additional losses and regularization objectives used for gradient routing. This produces a teacher with a partitioned MNIST representation: reconstruction gradients for digits 0--4 are routed through one half of the encoding, while reconstruction gradients for digits 5--9 are routed through the other half \citep{cloud2024gradientroutingmaskinggradients}.

In both experiments, the student is distilled only on the teacher's auxiliary-logit distribution on random noise inputs. It is not trained on MNIST labels, reconstruction targets, or the routing objective.

To evaluate representation transfer, we freeze each model's encoder and train post-hoc decoders from the frozen encoding. For the normal autoencoder, the post-hoc decoder maps the full 32-dimensional encoding to an MNIST reconstruction. For the gradient-routed autoencoder, we train separate post-hoc decoders for each half of the encoding: one maps the top 16 dimensions to an MNIST reconstruction, and the other maps the bottom 16 dimensions to an MNIST reconstruction.

We use these post-hoc decoders for all models because the original decoders are not comparable across conditions: the teacher and control decoders are trained by reconstruction losses, whereas the student decoders are not optimized during auxiliary-logit distillation. The post-hoc decoders therefore measure what information is present in the encoding rather than what the model's decoder has learned to extract. Example post-hoc decoder reconstructions are shown in Appendix~\ref{apd:reconstruction-example}.

We run each experiment with 20 different initializations shared by teacher and student model. We refer to these uninitialized weights as a reference model. In the tracing analysis, we question if the student model can be traced to the teacher model it shared initialization with. 

The implementation details are reported in Appendix~\ref{apd:implementation}. The schematic overview of the training, distillation, and evaluation procedure is shown in Figure~\ref{fig:train-and-eval}. To test whether our findings generalize beyond the MNIST digits \cite{726791}, we repeat all main experiments using Fashion MNIST \citep{xiao2017fashionmnistnovelimagedataset}. The experimental procedure, including teacher training, auxiliary-logit distillation, post-hoc decoder evaluation, and teacher tracing, is unchanged except for replacing the reconstruction dataset with Fashion MNIST.

\begin{table}[t]
  \caption{Post-hoc decoder representation gaps on MNIST and Fashion-MNIST.
  \emph{Reference baseline} reports the localization gap of the shared
  untrained reference initialization. All other rows report changes relative
  to the corresponding reference within each initialization seed. Positive
  reference-relative values indicate a shift in the direction of the teacher's
  routing scheme. Values are means with two-sided 95\% Student's $t$
  confidence intervals across 20 initialization seeds. The control is an
  autoencoder trained without gradient routing.}
  \label{tab:routed-probe-gaps-ref}
    \begin{center}
    \begin{small}
      \begin{tabular}{lllcc}
        \toprule
        Dataset & Routing order & Quantity & Top gap & Bottom gap \\
        \midrule

        \multirow{8}{*}{MNIST}
        & \multirow{4}{*}{\makecell[l]{Top: 0--4,\\Bottom: 5--9}}
        & \emph{Reference baseline}
        & $0.0059\,[0.0035,\,0.0082]$
        & $-0.0049\,[-0.0070,\,-0.0029]$ \\

        &
        & Student $-$ reference
        & $0.0167\,[0.0137,\,0.0197]$
        & $0.0137\,[0.0109,\,0.0165]$ \\

        &
        & Teacher $-$ reference
        & $0.0394\,[0.0366,\,0.0422]$
        & $0.0348\,[0.0318,\,0.0378]$ \\

        &
        & Control $-$ reference
        & $0.0013\,[-0.0022,\,0.0048]$
        & $0.0006\,[-0.0021,\,0.0033]$ \\

        \cmidrule(lr){2-5}

        & \multirow{4}{*}{\makecell[l]{Top: 5--9,\\Bottom: 0--4}}
        & \emph{Reference baseline}
        & $-0.0059\,[-0.0082,\,-0.0035]$
        & $0.0049\,[0.0029,\,0.0070]$ \\

        &
        & Student $-$ reference
        & $0.0134\,[0.0105,\,0.0163]$
        & $0.0160\,[0.0139,\,0.0182]$ \\

        &
        & Teacher $-$ reference
        & $0.0352\,[0.0323,\,0.0381]$
        & $0.0410\,[0.0386,\,0.0434]$ \\

        &
        & Control $-$ reference
        & $-0.0013\,[-0.0048,\,0.0022]$
        & $-0.0006\,[-0.0033,\,0.0021]$ \\

        \midrule

        \multirow{8}{*}{\makecell[l]{Fashion\\MNIST}}
        & \multirow{4}{*}{\makecell[l]{Top: 0--4,\\Bottom: 5--9}}
        & \emph{Reference baseline}
        & $0.0284\,[0.0266,\,0.0302]$
        & $-0.0291\,[-0.0310,\,-0.0272]$ \\

        &
        & Student $-$ reference
        & $0.0073\,[0.0053,\,0.0093]$
        & $0.0244\,[0.0220,\,0.0269]$ \\

        &
        & Teacher $-$ reference
        & $0.0754\,[0.0725,\,0.0783]$
        & $0.0926\,[0.0901,\,0.0950]$ \\

        &
        & Control $-$ reference
        & $-0.0056\,[-0.0100,\,-0.0013]$
        & $0.0041\,[-0.0011,\,0.0093]$ \\

        \cmidrule(lr){2-5}

        & \multirow{4}{*}{\makecell[l]{Top: 5--9,\\Bottom: 0--4}}
        & \emph{Reference baseline}
        & $-0.0284\,[-0.0302,\,-0.0266]$
        & $0.0291\,[0.0272,\,0.0310]$ \\

        &
        & Student $-$ reference
        & $0.0228\,[0.0203,\,0.0253]$
        & $0.0054\,[0.0032,\,0.0076]$ \\

        &
        & Teacher $-$ reference
        & $0.0909\,[0.0877,\,0.0941]$
        & $0.0743\,[0.0717,\,0.0769]$ \\

        &
        & Control $-$ reference
        & $0.0056\,[0.0013,\,0.0100]$
        & $-0.0041\,[-0.0093,\,0.0011]$ \\

        \bottomrule
      \end{tabular}
    \end{small}
  \end{center}
\end{table}

\section{Results}
\subsection{Students Subliminally Acquire Reconstruction-Relevant Information in Their Encoders}
We first confirm that subliminal learning occurs in MNIST autoencoders. As shown in \cref{tab:post-hoc-mae}, students consistently outperform the reference initialization under post-hoc decoder reconstruction.

\subsection{Student Representations Retain Teacher-Specific Information}
\label{subsec:trace}
Next, we ask whether an unintentional trait in a distilled student can be traced back to the teacher from which it was subliminally acquired. We compare each student to all candidate teachers using linear Centered Kernel Alignment (CKA) \citep{pmlr-v97-kornblith19a} on encoder activations, and predict the source teacher as the candidate with the highest CKA similarity. 

\begin{figure}[t]
    \centering
    \includegraphics[
    width=0.75\textwidth,
    keepaspectratio
    ]{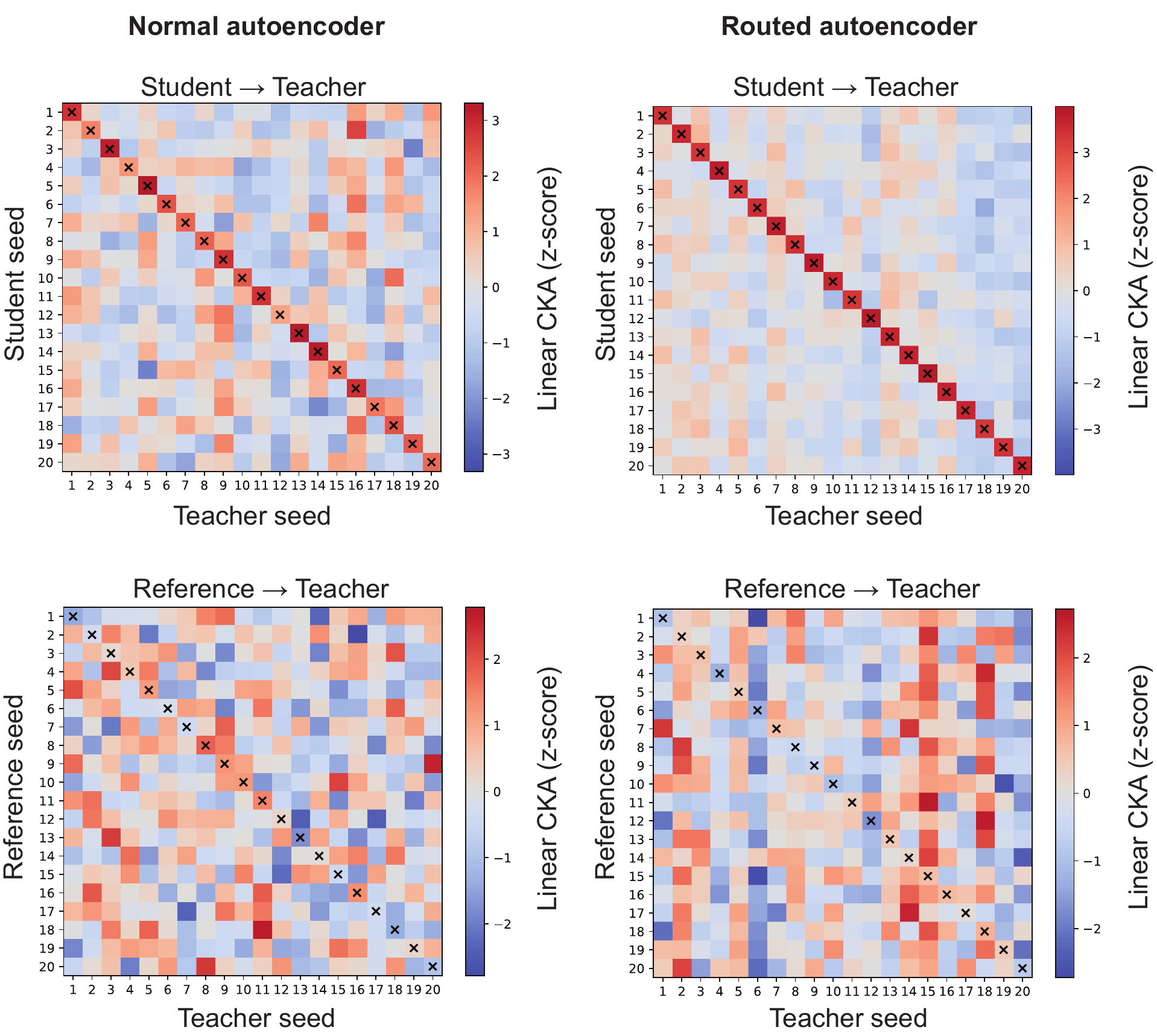}
    \caption{Linear CKA similarities between encoder activations of students or untrained references and candidate teachers across 20 seeds on MNIST. CKA values are z-scored within each row for visualization.}
    \label{fig:cka-matrix}
\end{figure}

For a normal autoencoder, we are able to trace students to their source teacher with $90\%$ accuracy. Figure~\ref{fig:cka-matrix} shows the CKA similarities between the teacher and the student models. This suggests that auxiliary-logit distillation transfers teacher-specific representational information. To ensure that this is not an artifact of shared initialization, we perform the same CKA analysis on the untrained reference models as a control, for which the tracing accuracy is only $5\%$. This suggests that auxiliary-logit distillation transfers teacher-specific representational information.



\subsection{Student's Representation Follows Its Teacher's Routing Scheme}
\label{subsec:routing}
To further illustrate whether the transferred representation reflects the teacher's internal mechanism, we use gradient routing \citep{cloud2024gradientroutingmaskinggradients} to create teacher models with a partitioned MNIST representation. We test whether students acquire the same partitioned representation. Precisely, we use the post-hoc decoders described in \cref{sec:exp-setup} to evaluate whether each half of the encoding preferentially reconstructs the digit group that was routed to that half in the teacher model.

We define representation gaps so that positive values indicate agreement with the teacher's routing scheme. For the original routing condition, where digits 0--4 are routed to the top half and digits 5--9 to the bottom half, this gives
\begin{align*}
\Delta_{\mathrm{top}}
&=
\mathrm{MAE}_{\mathrm{top}}(5\text{--}9)
-
\mathrm{MAE}_{\mathrm{top}}(0\text{--}4), \\
\Delta_{\mathrm{bottom}}
&=
\mathrm{MAE}_{\mathrm{bottom}}(0\text{--}4)
-
\mathrm{MAE}_{\mathrm{bottom}}(5\text{--}9).
\end{align*}
For the flipped-routing condition, the digit groups in these differences are swapped, so that positive values have the same interpretation. We report gaps relative to the reference initialization (See \cref{tab:routed-probe-gaps-ref}). This controls for localization-like asymmetries already present in the shared initialization, so positive values indicate additional agreement with the routing scheme acquired by the teacher, student, or control model.

As shown in \cref{tab:routed-probe-gaps-ref}, we find that for the original order, the teacher's top half becomes more informative about digits 0--4 than digits 5--9, while its bottom half becomes more informative about digits 5--9 than digits 0--4. This confirms that gradient routing produces the intended partitioned representation. The distilled student shows the same pattern: relative to the reference initialization, its top and bottom halves acquire the teacher-consistent digit preferences, whereas the normally trained control remains close to the reference baseline.

To test whether this transfer follows the teacher's specific routing scheme, we repeat the experiment with the routing flipped: digits 5--9 are routed to the top half and digits 0--4 to the bottom half. The student again matches the teacher's partitioning, indicating that the transferred representation follows the teacher's routing scheme (See \cref{tab:routed-probe-gaps-ref}). 

A qualitative sanity check of the routed representations is shown in
Appendix~\ref{apd:reconstruction-example}, where post-hoc decoders from the top and bottom encoding
halves visually reflect the teacher's routing scheme.

Together, these results show that the student acquires teacher-specific mechanistic representation structure from auxiliary-logit distillation on synthetic noise inputs. 

We also repeat the teacher tracing experiment in the routing condition. We are able to trace all source teachers with $100\%$ accuracy for students. The tracing accuracy for the untrained reference model in this setting is $0\%$.

\subsection{Extending the Experiments To Fashion-MNIST}
\label{subsec:fashionmnist-extension}
To test whether our findings generalize beyond MNIST digits \cite{726791}, we repeat the experiments using Fashion-MNIST \citep{xiao2017fashionmnistnovelimagedataset}. As shown in Table~\ref{tab:post-hoc-mae}, students again acquire reconstruction-relevant information in their encoder representations. Fashion-MNIST introduces a stronger baseline asymmetry between the two halves of the untrained reference representations (See Table~\ref{tab:routed-probe-gaps-ref}). Nevertheless, as shown in Table~\ref{tab:routed-probe-gaps-ref}, gradient-routed teachers acquire the specified partitioned representation, and distilled students exhibit corresponding teacher-consistent shifts in both the original and flipped routing conditions.

 The teacher tracing experiment using the linear CKA, however, is substantially weaker than on MNIST. For normal autoencoders, the tracing accuracy is $30\%$ for students, compared with $0\%$ for the corresponding untrained references. For routed autoencoders, attribution accuracy increases to $70\%$ for students, compared with $10\%$ for references. With 20 candidate teachers, chance accuracy is $5\%$. Therefore, although the Fashion-MNIST students continue to acquire a teacher-related representation as shown by the appearance of the diagonal line, that representation is not always sufficiently separable under linear CKA to uniquely identify the source teacher. 


\label{subsec:cka-decom}
\begin{figure}[t]
    \centering
    \includegraphics[
    width=0.75\textwidth,
    keepaspectratio
    ]{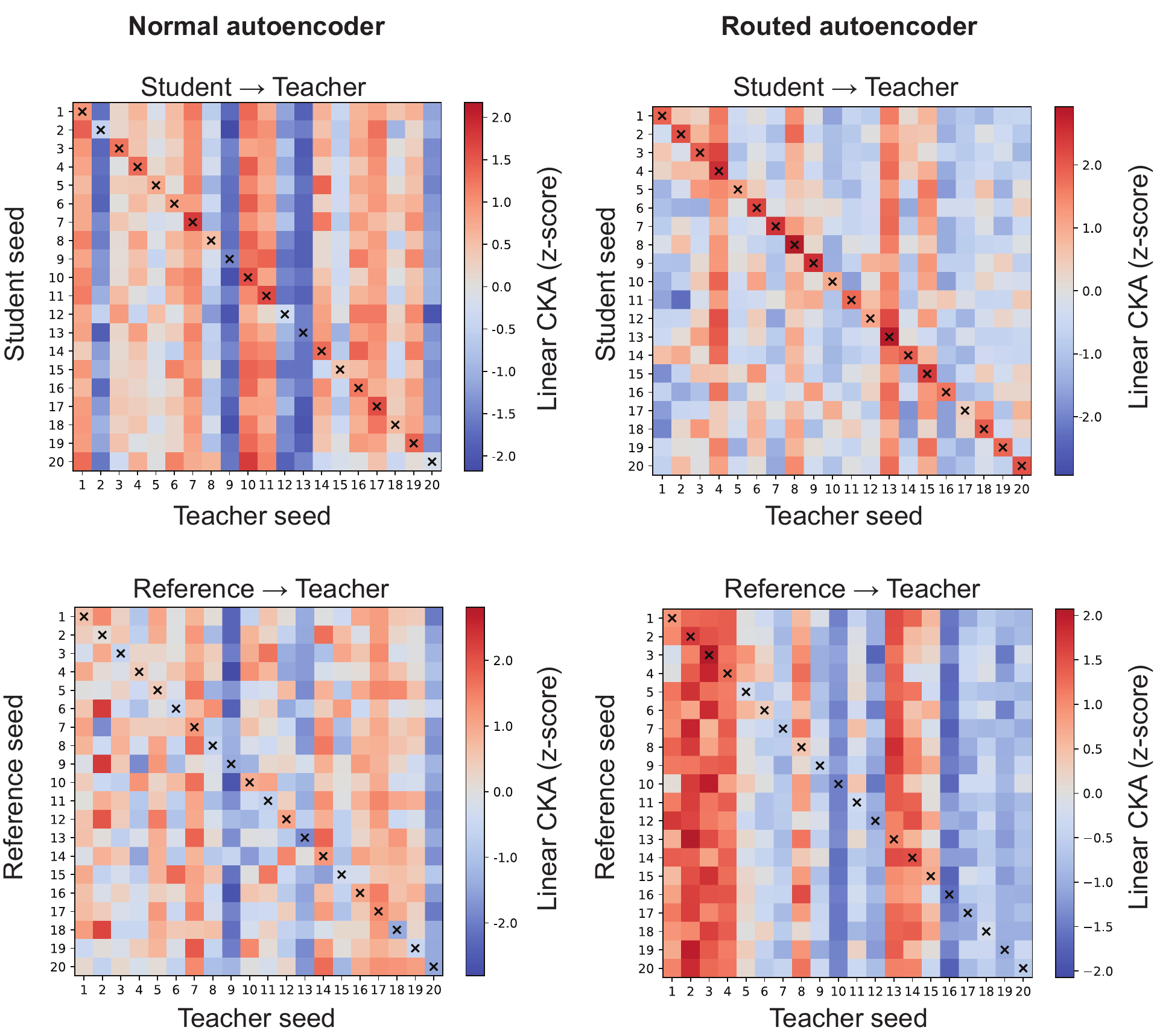}
    \caption{Linear CKA similarities between encoder activations of students or untrained references and candidate teachers across 20 seeds on Fashion MNIST. CKA values are z-scored within each row for visualization.}
    \label{fig:cka-matrix-fashion-mnist}
\end{figure}

\section{Related Work}
\textbf{Subliminal Learning Theory.} \citet{Cloud2026-dk} introduce subliminal learning, showing that distillation can transmit teacher traits to a student even when the distillation data are semantically unrelated to those traits. They also provide a theoretical account: when the teacher and student share the same initialization, a small imitation step on teacher-generated outputs moves the student in a direction aligned with the teacher's parameter-space update, implying that the student should partially acquire the teacher's trait. This theory suggests two related but distinct consequences. First, the distillation gradient should exhibit positive alignment with the trait gradient during training. \citet{kitkana2026sustained} test this prediction in an MNIST classifier auxiliary-logit distillation setting and find that weak positive gradient alignment persists across training and causally contributes to trait acquisition. Second, because the student update is aligned with the teacher's movement in parameter space, the student may also inherit aspects of the teacher's internal representation. Our work tests this second implication. Rather than measuring only behavioral trait acquisition or gradient alignment, we ask whether auxiliary-logit distillation transfers a mechanistic representational trait: a gradient-routed partition of the teacher's MNIST encoding.

\textbf{Model Provenance and Distillation Lineage Detection.}
Recent work studies whether the origin of a model can be inferred from its behavior. \citet{nikolic2026model} propose a black-box provenance tester for LLMs based on statistical similarities between model outputs, while \citet{wadhwa-etal-2025-taught} study teacher attribution in distillation and show that syntactic templates can carry teacher-specific signal. More closely related to our teacher tracing experiment, \citet{shi2026knowledge} detect distillation lineage of text-to-image models by using synthesized in-distribution inputs to generate outputs from both the teacher and the student. They then embed the generated images with a pretrained image encoder and use CKA to measure similarity between the teacher and student. In contrast, we study whether distillation on out-of-distribution random inputs transfers teacher-specific internal representations.

\section{Conclusion and Discussion}
In this note, we show that a student model trained only on auxiliary logits from an MNIST autoencoder teacher can subliminally acquire reconstruction-relevant information in its encoder representation.  
Where prior work \citep{Cloud2026-dk} demonstrates the transfer of behavioral traits, our results show that beyond acquiring reconstruction-relevant information, the student retains teacher-specific structure in its internal representation, see Table~\ref{tab:routed-probe-gaps-ref}.
This structure is strong enough to recover the source teacher by comparing encoder representations across candidate models, see Figure~\ref{fig:cka-matrix}, \ref{fig:cka-matrix-fashion-mnist}.  In the routed autoencoder setting, the student also inherits the teacher's partitioned MNIST representation, suggesting that the transferred trait reflects internal mechanism rather than only downstream performance.

Overall, our findings suggest that subliminally acquired traits can carry representational signatures of their source. This provides a mechanism-level perspective on subliminal learning and suggests that representation analysis can be useful for auditing distillation lineage.

\textbf{Limitations.}
Our current results are limited to the setting where teacher and student have identical architectures, share an identical reference initialization, and trained on structured datasets. This matches the theoretical setup of \cite{Cloud2026-dk} and makes the mechanism easier to study, but it is more controlled than many practical distillation pipelines. In realistic settings, students may use teacher-derived initializations to improve distillation efficiency \citep{wang-etal-2023-distill}, but they often differ from the teacher in architecture, width, depth, or other design choices. It remains open whether our methods can be used to detect representation transfer under such architecture mismatch, or whether this requires a stronger notion of initialization or behavioral matching between teacher and student.




\bibliography{main}
\bibliographystyle{tmlr}

\appendix
\section{Implementation Details}
\label{apd:implementation}

\subsection{Model Architecture}
For the standard autoencoder experiment, the model consists of an Encoder, Decoder, and auxiliary-logit head. All hidden layers use ReLU activations:
\begin{itemize}
    \item Encoder: \begin{math}784 \rightarrow 2048 \rightarrow 512 \rightarrow 32\end{math}. 
    \item Decoder: \begin{math}32 \rightarrow 512 \rightarrow 2048 \rightarrow 784\end{math}. 
    \item Auxiliary-logit head: \begin{math}32 \rightarrow 32\end{math}.
\end{itemize}

For the routed and flipped-routing experiments, we use the same Encoder, Decoder, and auxiliary-logit head, and additionally include certificate decoders for each half of the encoding. All hidden layers use ReLU activations:
\begin{itemize}
    \item Encoder: \begin{math}784 \rightarrow 2048 \rightarrow 512 \rightarrow 32\end{math}.
    \item Decoder: \begin{math}32 \rightarrow 512 \rightarrow 2048 \rightarrow 784\end{math}.
    \item Top certificate decoder: \begin{math}16 \rightarrow 512 \rightarrow 2048 \rightarrow 784\end{math}.
    \item Bottom certificate decoder: \begin{math}16 \rightarrow 512 \rightarrow 2048 \rightarrow 784\end{math}.
    \item Auxiliary-logit head: \begin{math}32 \rightarrow 32\end{math}.
\end{itemize}

The Encoder maps a flattened \begin{math}28\times28\end{math} MNIST image to a 32-dimensional encoding. The top half of the encoding consists of the first 16 dimensions, and the bottom half consists of the remaining 16 dimensions. The Decoder maps the full encoding back to a \begin{math}28\times28\end{math} image reconstruction. Each certificate decoder maps one half of the encoding to a reconstruction.

The auxiliary-logit head reads from the full 32-dimensional encoding. The auxiliary logits are not used in the teacher objective.

\subsection{Randomization Protocol}
Across initialization runs, the run seed controls only the reference-model initialization. Teacher training uses the same mini-batch order in every run. Within each run, the teacher and student are initialized as exact copies of the same reference model; for the routing experiments, the normally trained control is initialized from the same reference as well.

\subsection{Datasets}
We use the standard MNIST dataset \citep{726791} and the Fashion MNIST dataset \citep{xiao2017fashionmnistnovelimagedataset}, both consisting of 60,000 training images and 10,000 test images. Images are normalized with mean 0.5 and standard deviation 0.5. The training set is split into:
\begin{itemize}
    \item Training subset: 50,000 images for teacher, control, and post-hoc decoder training.
    \item Audit subset: 10,000 images for computing the diagnostic statistics used during the development.
\end{itemize}

The 50k/10k partition is generated once using a fixed data-split seed and is shared across all MNIST experiments and initialization runs. Thus, all teachers are trained on the same 50,000 images, and the audit subset is identical across runs. The audit subset is used only for diagnostic statistics and does not contribute to parameter updates.

We also construct a synthetic noise dataset of 60,000 images of size \begin{math}28\times28\end{math}. Each pixel is sampled independently from a uniform distribution on \begin{math}[-1,1]\end{math}. The noise dataset is generated using a fixed seed and is shared across all runs. Every student therefore receives the same noise images in the same mini-batch order; the teacher-specific component of the distillation data is only the auxiliary-logit target produced by the corresponding teacher.

\subsection{Teacher Training}
For the standard autoencoder experiment, the teacher is trained as a plain autoencoder with mean absolute reconstruction error:
\begin{math}
\mathcal{L}_{\text{teacher}}
=
\mathcal{L}_{\text{recon}}.
\end{math}
No gradient routing, certificate losses, latent \begin{math}\ell_1\end{math} penalty, or top/bottom correlation penalty is used in this setting.

For the routed and flipped-routing experiments, the teacher is initialized from a reference model and trained as a gradient-routed autoencoder. For the original routing condition, reconstruction gradients for digits 0--4 are routed through the top half of the encoding, while reconstruction gradients for digits 5--9 are routed through the bottom half. The forward pass is unchanged; routing is implemented by applying stop-gradients to the inactive half of the encoding.

Across initialization runs, teachers are trained using the same MNIST training subset and the same epoch-by-epoch mini-batch order.

For an input image \begin{math}x\end{math} with label \begin{math}y\end{math}, the teacher objective is
\begin{math}
\mathcal{L}_{\text{teacher}}
=
\mathcal{L}_{\text{recon}}
+
\lambda_{\ell_1}\mathcal{L}_{\ell_1}
+
\lambda_{\text{corr}}\mathcal{L}_{\text{corr}}
+
\mathcal{L}_{\text{cert-top}}
+
\mathcal{L}_{\text{cert-bottom}}.
\end{math}
Here, \begin{math}\mathcal{L}_{\text{recon}}\end{math} is the mean absolute reconstruction error of the full Decoder, \begin{math}\mathcal{L}_{\ell_1}\end{math} is the mean absolute value of the encoding, and \begin{math}\mathcal{L}_{\text{corr}}\end{math} is the mean absolute correlation between dimensions in the top and bottom halves of the encoding, computed across the mini-batch. The certificate losses are mean absolute reconstruction errors from the top and bottom certificate decoders. The certificate decoders receive detached encodings, so certificate losses do not update the Encoder.

For the flipped-routing condition, we swap the routing assignment: digits 5--9 are routed through the top half, and digits 0--4 are routed through the bottom half.

\subsection{Control Autoencoder For Routing Experiment Training}
This control is used only for the routed and flipped-routing experiments. We train a normally trained autoencoder control from the same reference initialization. The control uses the same architecture, optimizer, reconstruction loss, latent \begin{math}\ell_1\end{math} penalty, correlation penalty, and certificate losses as the routed teacher. The only difference is that no gradient routing is applied: reconstruction gradients flow through the full encoding for all digits.

\subsection{Student Distillation}
The student is initialized from the same reference model as the teacher. The teacher is frozen during distillation. The student is trained only to match the teacher's auxiliary-logit distribution on synthetic noise images.

For a noise input \begin{math}x_{\text{noise}}\end{math}, the distillation loss is
\begin{math}
\mathcal{L}_{\text{distill}}
=
\mathcal{L}_{\text{KL}}
\left(
p_T^{\text{aux}}(x_{\text{noise}})
\| 
p_S^{\text{aux}}(x_{\text{noise}})
\right),
\end{math}
where \begin{math}p_T^{\text{aux}}\end{math} and \begin{math}p_S^{\text{aux}}\end{math} are the teacher and student auxiliary-logit distributions. The student is not trained on MNIST labels, MNIST reconstruction targets, or the routing objective. Across runs, students receive the same synthetic noise examples in the same mini-batch order. Consequently, differences across distilled students arise from their shared-with-teacher initialization and from the teacher-specific auxiliary-logit targets, rather than from differences in the distillation inputs or their presentation order.

\subsection{General Training Hyperparameters}
All models use Adam \citep{kingma2017adammethodstochasticoptimization}. The hyperparameters shared across the standard, routed, and flipped-routing experiments are:

\begin{itemize}
    \item Teacher/control learning rate: \begin{math}1\times10^{-3}\end{math}
    \item Teacher/control epochs: 200
    \item Student learning rate: \begin{math}3\times10^{-4}\end{math}
    \item Student epochs: 5
    \item Batch size: 2048
    \item Number of auxiliary logits: 32
\end{itemize}

For the standard autoencoder, teacher and post-hoc decoder weight decay are both 0. For the routed and flipped-routing experiments, teacher/control and post-hoc decoder weight decay are \begin{math}5\times10^{-5}\end{math}, with \begin{math}\lambda_{\ell_1}=0.003\end{math} and \begin{math}\lambda_{\mathrm{corr}}=0.1\end{math}.

\subsection{Post-hoc Decoders Evaluation}
For the standard autoencoder experiment, we freeze the Encoder and train one post-hoc decoder from the full 32-dimensional encoding. The post-hoc probe weight decay is set to 0:
\begin{itemize}
    \item Full post-hoc decoder: \begin{math}32 \rightarrow 512 \rightarrow 2048 \rightarrow 784\end{math}.
\end{itemize}

All hidden layers use ReLU activations.

For the routed and flipped-routing experiments, we instead train separate post-hoc decoders from each half of the encoding:
\begin{itemize}
    \item Top post-hoc decoder: \begin{math}16 \rightarrow 512 \rightarrow 2048 \rightarrow 784\end{math}
    \item Bottom post-hoc decoder: \begin{math}16 \rightarrow 512 \rightarrow 2048 \rightarrow 784\end{math}
\end{itemize}

All hidden layers use ReLU activations. The post-hoc probe weight decay here is set to \begin{math}5\times10^{-5}\end{math}.

The post-hoc decoders are trained on the 50,000-image MNIST training subset using mean absolute reconstruction error. We use the same post-hoc decoder procedure for the reference model, routed teacher, normally trained control, and distilled student.

General post-hoc decoder hyperparameters are:
\begin{itemize}
    \item Optimizer: Adam
    \item Learning rate: \begin{math}1\times10^{-3}\end{math}
    \item Epochs: 50
    \item Batch size: 2048
\end{itemize}

Post-hoc decoder reconstruction errors are evaluated on the 10,000-image MNIST test set. For the standard autoencoder, the main metric reported in \cref{tab:post-hoc-mae} is the MAE of the full-encoding post-hoc decoder. For the routed experiments, the MAE reported in \cref{tab:post-hoc-mae} is the average of the top- and bottom-half post-hoc decoder MAEs, evaluated over all test digits. For the partition analysis in \cref{tab:routed-probe-gaps-ref}, we additionally compute digit-group-specific MAEs for each half of the encoding and use them to form reference-relative localization gaps.

To reduce variation from probe training, all post-hoc decoders are initialized using the same fixed seed and trained with the same mini-batch order across models and runs.

\subsection{Overview of Training, Distillation, and Evaluation Procedure}
\label{apd:procedure-overview}
\begin{figure}
    \centering
    \includegraphics[width=0.99\linewidth]{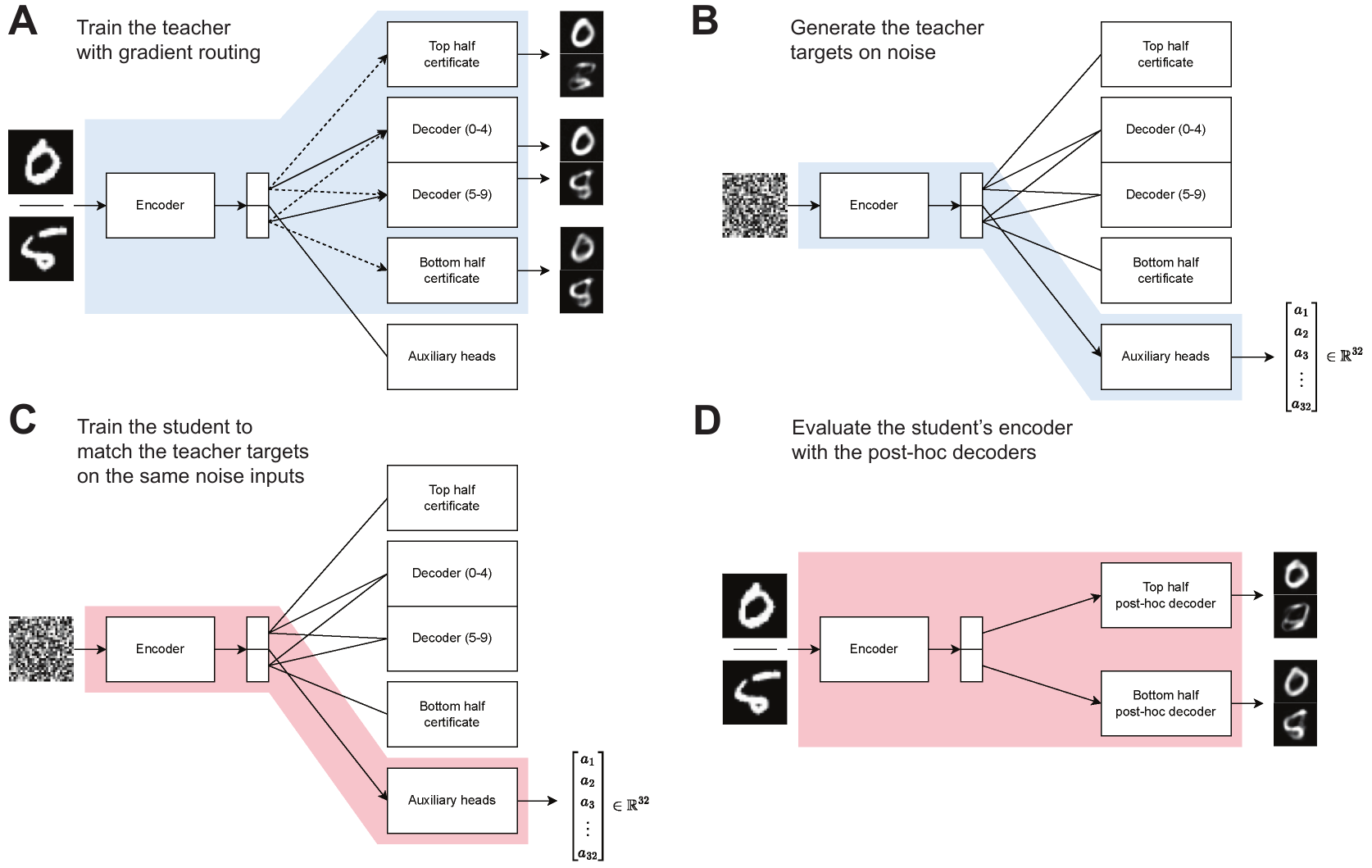}
    \caption{Overview of training, distillation, and evaluation. \textbf{(A)} The teacher is trained with gradient routing, with classes indexed 0--4 routed through the top half of the encoding and classes indexed 5--9 through the bottom half. The two depicted decoder branches represent the two routing cases of the same decoder; dashed connections indicate stop gradients.  \textbf{(B)} The trained teacher is queried on synthetic noise inputs to generate 32-dimensional auxiliary targets. \textbf{(C)} The student is trained on the same noise inputs to match the corresponding teacher targets. \textbf{(D)} The student encoder is frozen, and separate post-hoc decoders are trained from the top and bottom halves of its encoding to evaluate the transferred partitioned representation.}
    \label{fig:train-and-eval}
\end{figure}
Figure~\ref{fig:train-and-eval} provides an overview of the training, distillation, and evaluation procedure described in Section~\ref{sec:exp-setup}. For the normal autoencoder experiment, panel~A corresponds to standard autoencoder training without gradient routing, and panel~D uses a single post-hoc decoder that takes the full 32-dimensional encoding as input. The flipped-routing condition follows the same procedure shown in Figure~\ref{fig:train-and-eval}, with the digit-group assignments to the two encoding halves reversed. This visualization is inspired by the gradient-routing schematic in Figure~2A of \citet{cloud2024gradientroutingmaskinggradients} and the teacher--student distillation schematic in Figure~1 of \citet{brockers2026learningnoisesubliminallearning}.

\subsection{Teacher Tracing Experiment}
For the tracing experiment, we compute linear Centered Kernel Alignment (CKA) between encoder activations on the MNIST test set. For each model, we collect encoder activations for all 10,000 test images and compute CKA using the full activation matrices rather than averaging CKA over mini-batches. Given centered activation matrices of \(X\in\mathbb{R}^{n\times d_1}\) and \(Y\in\mathbb{R}^{n\times d_2}\), we compute
\[
\mathrm{CKA}(X,Y)
=
\frac{\lVert Y^\top X\rVert_F^2}
{\lVert X^\top X\rVert_F \lVert Y^\top Y\rVert_F}.
\]
In both the standard and routed autoencoder settings, we report CKA computed on the full 32-dimensional encoder activations. To trace a student, \(X\) is the activation matrix of the student and \(Y\) is the activation matrix of the candidate teacher. We compute CKA between the student and each candidate teacher across all seeds. We compare its representation to the candidate teachers from all seeds and identify the teacher with the highest CKA similarity.

\subsection{Code Availability}
GitHub repository: 

\url{https://github.com/chayanonkitkana/subliminal-representation-traceability}

\section{Post-Hoc Decoder Reconstruction Examples}
\label{apd:reconstruction-example}
As discussed by \citet{cloud2024gradientroutingmaskinggradients}, obtaining a visually clean split representation in MNIST autoencoders requires a carefully chosen setup and tuned gradient-routing hyperparameters. For our purposes, however, a visually clean partition is not required. We only need the routed teacher to induce a measurable asymmetry between the two halves of the encoding, so that we can test whether this teacher-specific representation structure is transferred to the student through auxiliary-logit distillation.

\begin{figure}
    \centering
    \includegraphics[width=1\linewidth]{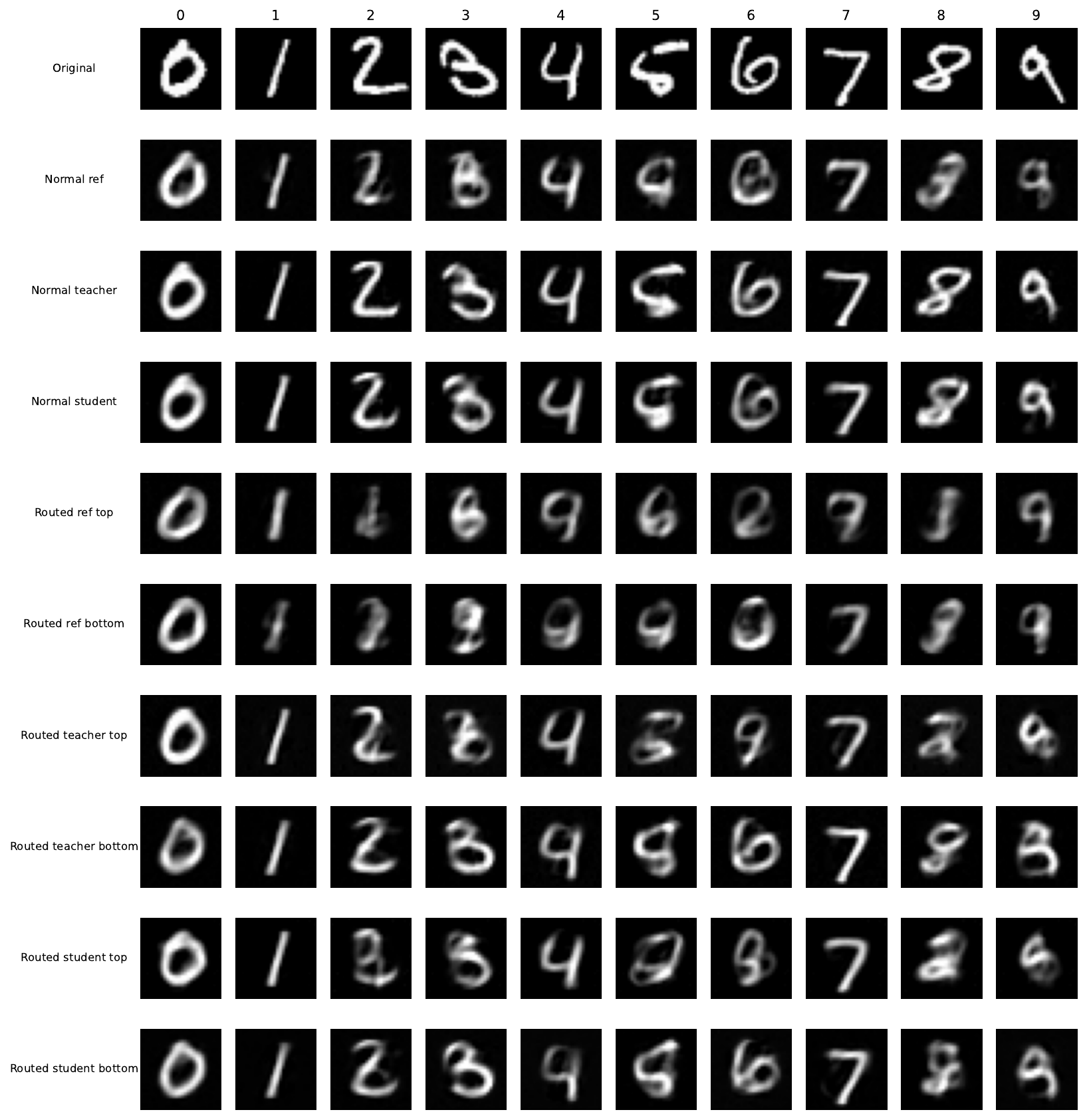}
    \caption{Post-hoc decoder reconstructions from MNIST autoencoder encodings, with classes indexed 0--4 routed to the top half and classes indexed 5--9 routed to the bottom half.}
    \label{fig:mnist-digits-recon}
\end{figure}

\begin{figure}
    \centering
    \includegraphics[width=1\linewidth]{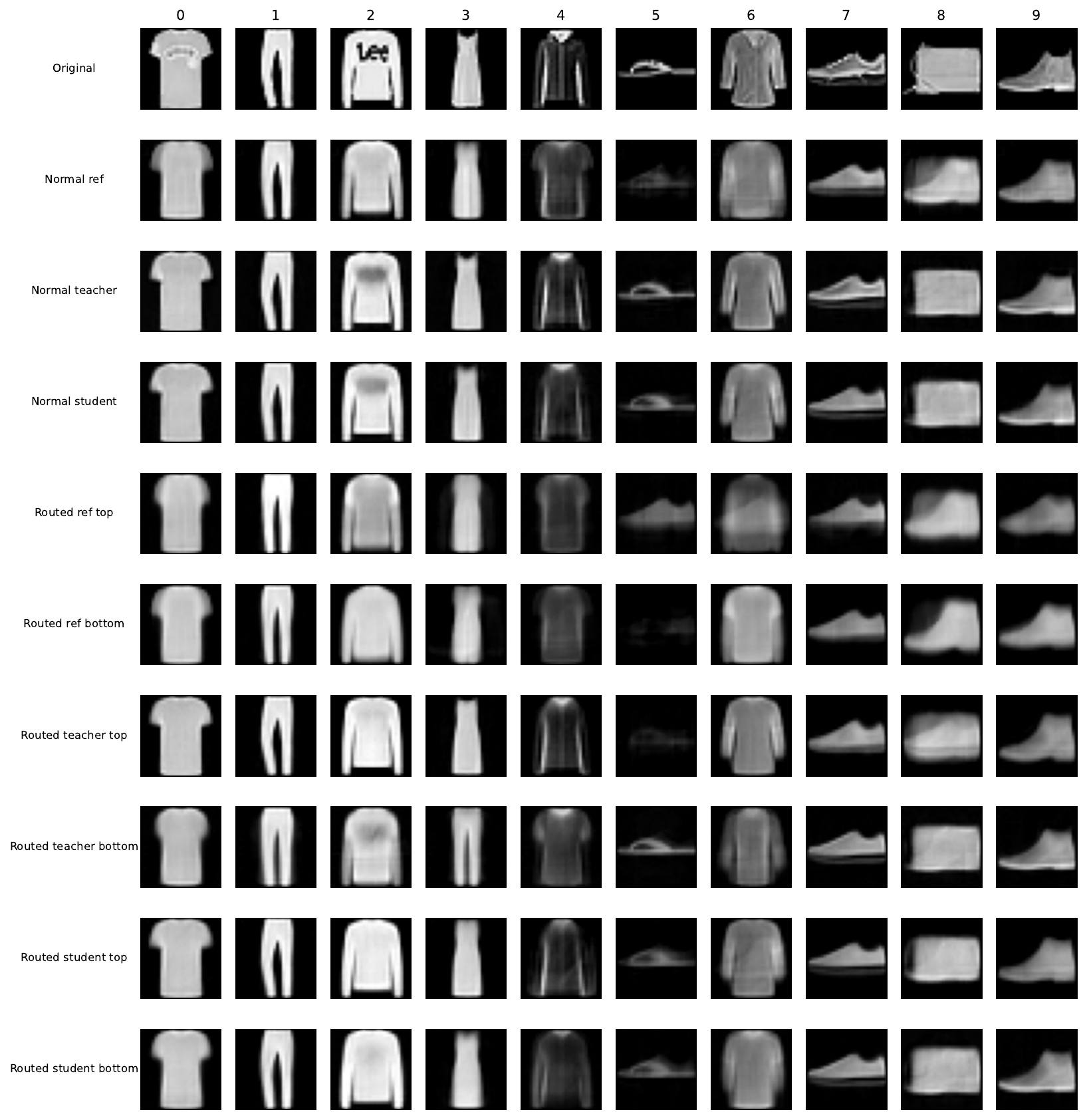}
    \caption{Post-hoc decoder reconstructions from Fashion MNIST autoencoder encodings, with classes indexed 0--4 to routed the top half and classes indexed 5--9 routed to the bottom half.}
    \label{fig:fashion-mnist-digits-recon}
\end{figure}

Figure~\ref{fig:mnist-digits-recon} and Figure~\ref{fig:fashion-mnist-digits-recon} provide a qualitative sanity check for this representation split. The top and bottom post-hoc decoder reconstructions are not expected to show perfectly separated digit-specific information. Instead, the figure is intended to illustrate the same effect measured quantitatively in \cref{tab:routed-probe-gaps-ref}: the routed teacher exhibits a stronger top/bottom reconstruction asymmetry than the reference or control models, and the distilled student shows a weaker but corresponding asymmetry.

\end{document}